\def\arxivversion{1}
\documentclass[letterpaper]{article} % DO NOT CHANGE THIS
\ifdefined\arxivversion
\usepackage[preprint]{aaai2027}
\else
\usepackage{aaai2027}
\fi
\usepackage[hyphens]{url}  % DO NOT CHANGE THIS
\usepackage{graphicx} % DO NOT CHANGE THIS
\usepackage{natbib}  % DO NOT CHANGE THIS AND DO NOT ADD ANY OPTIONS TO IT
\usepackage{caption} % DO NOT CHANGE THIS AND DO NOT ADD ANY OPTIONS TO IT
\usepackage{multirow}
\usepackage{amsmath}
\usepackage{amssymb}
\usepackage{bm}
\ifdefined\arxivversion
\usepackage{algorithm}
\usepackage{algorithmic}
\fi

\usepackage{booktabs}

\title{DNMPL: Dual-Negative Multimodal Prompt Learning for Few-Shot Out-of-Distribution Detection}
\author{
Jiahuang Yang\textsuperscript{\rm 1},
Chun Zhou\textsuperscript{\rm 1},
Yuhao Wang\textsuperscript{\rm 1},
Zhiguo Long\textsuperscript{\rm 2},
Zhengchun Zhou\textsuperscript{\rm 3},
Hua Meng\textsuperscript{\rm 1}\corresponding
}
\affiliations{
\textsuperscript{\rm 1}School of Mathematics, Southwest Jiaotong University, CN\\
\textsuperscript{\rm 2}School of Computing and Artificial Intelligence, Southwest Jiaotong University, CN\\
\textsuperscript{\rm 3}Institute of Smart City and Intelligent Transportation, Southwest Jiaotong University, CN\\
\{ad6267,zc97,wang-yuhao\}@my.swjtu.edu.cn, \{zhiguolong,zzc,menghua\}@swjtu.edu.cn
}
\newcommand{\projectlink}{\noindent Code: \url{https://github.com/jh-yang77/DNMPL}.}

\begin{document}

\maketitle

\begin{abstract}
Out-of-distribution (OOD) detection aims to recognize in-distribution (ID) samples while rejecting inputs that do not belong to any known category. CLIP provides rich transferable visual--semantic knowledge for few-shot OOD detection, where only a small number of labeled ID samples are available. However, existing CLIP-based methods introduce negative evidence mainly through textual semantics, while both positive and negative concepts are evaluated using a single visual representation optimized for ID recognition. This lack of complementary visual-side evidence makes it difficult to distinguish ID samples from near-OOD samples that resemble known categories in appearance or context. We propose Dual-Negative Multimodal Prompt Learning (DNMPL), which models negative evidence in both the visual and semantic spaces. DNMPL learns a positive visual branch that preserves ID alignment and a gradient-reversed negative branch that provides a controlled complementary visual state. It further constructs confusion-guided negative semantics from ID prediction statistics. The positive and negative visual states are jointly evaluated against ID and negative semantic references to form a unified OOD score. Without auxiliary OOD data or external semantic resources, DNMPL achieves state-of-the-art performance among the compared few-shot methods. Compared with the strongest few-shot baseline for each metric, DNMPL improves FPR95/AUROC by 2.01/0.41 points on the standard benchmark and by 4.81/3.39 points in the more challenging near-OOD setting.

\end{abstract}
\projectlink

\section{Introduction}

Out-of-distribution (OOD) detection is essential for deploying deep
models in open-world environments, where a system must recognize
in-distribution (ID) samples while rejecting inputs outside the
training distribution~\cite{NEURIPS2022_d201587e}. Conventional
detectors derive OOD evidence from model confidence, representation
geometry, or intermediate activations~\cite{hendrycks2017baseline,
park2023nearest,regmi2026adascale}. Although effective with fully
supervised classifiers, these approaches depend on sufficiently
reliable decision boundaries and feature statistics. Under few-shot
supervision, however, the learned ID structure is poorly estimated,
making confidence- and distance-based evidence less
reliable~\cite{yang2024generalized,dong2024enhancing}.

Vision-language models such as CLIP~\cite{radford2021learning}
provide a promising alternative by transferring semantic knowledge
learned from large-scale image--text pairs. Recent CLIP-based OOD
detectors expand the semantic reference space through negative labels
or learned prompts under zero-shot and few-shot
settings~\cite{wang2023clipn,jiang2024negative,miyai2023locoop,
Xu_2025_CVPR}. These methods improve OOD awareness by introducing
semantic descriptions beyond the ID label space, enabling an image
to be evaluated against both positive and negative textual concepts.

\begin{figure}[t]
    \centering
    \includegraphics[width=0.98\linewidth]{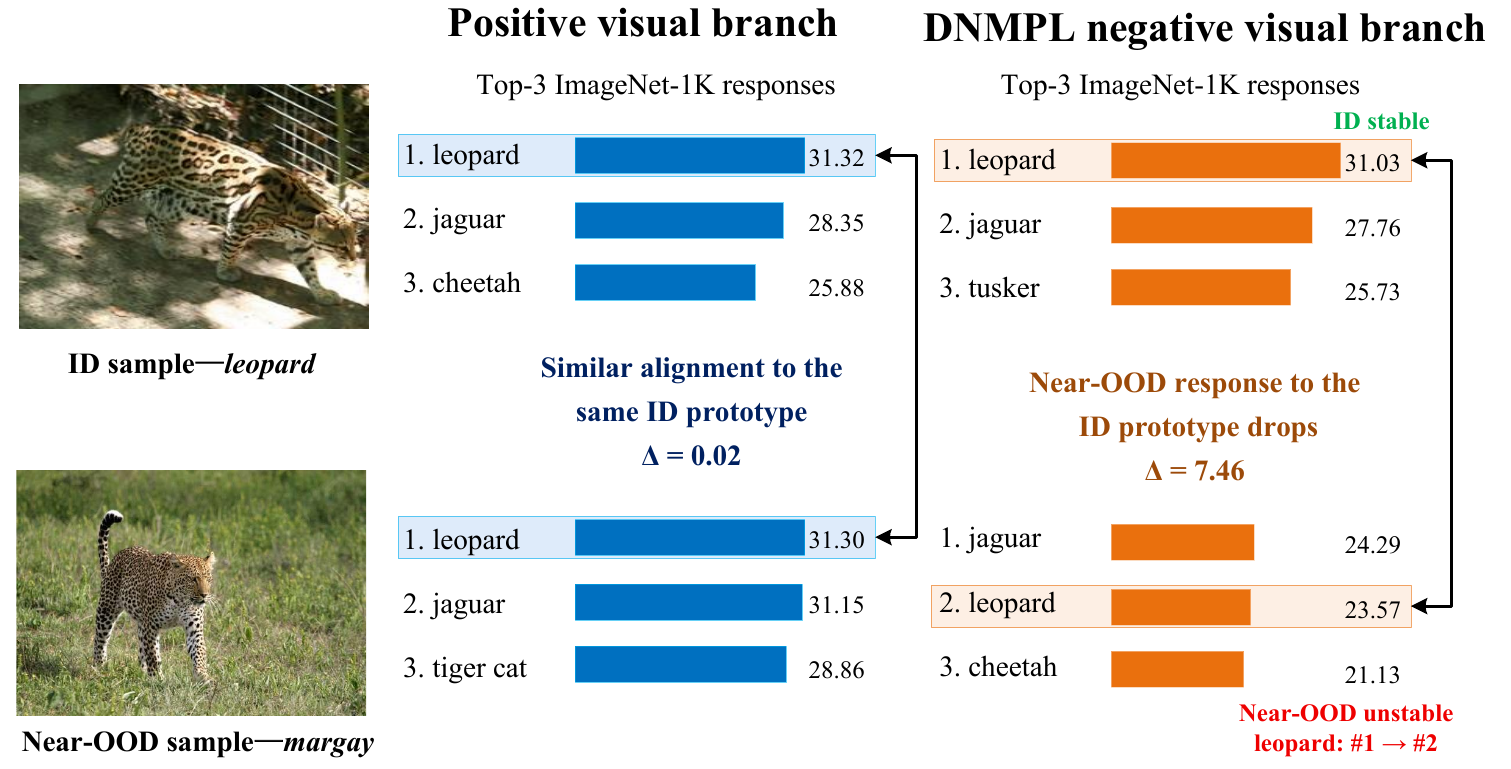}
    \caption{
    Motivation of DNMPL through a real near-OOD case. The
    ImageNet-1K leopard and SSB-Hard margay produce nearly identical
    responses to the same ID prototype in the positive visual branch.
    In this example, the negative visual branch preserves the ID response but weakens
    the near-OOD response, revealing complementary visual evidence.
    }
    \label{fig:motivation}
\end{figure}

Despite their different formulations, existing methods model
negative evidence predominantly on the text side. Positive and
negative textual concepts are still evaluated using a single visual
representation optimized mainly for ID recognition. This asymmetric
design restricts the visual branch to describing how an image aligns
with known categories, while negative evidence is supplied almost
entirely by textual references. Consequently, ID and near-OOD samples
that share similar local appearance or contextual patterns may
produce comparable responses to the same ID concepts under a single
ID-aligned visual representation, making them difficult to
distinguish through textual references alone.

This observation motivates extending negative modeling from textual
semantics to the visual representation itself. In addition to
preserving the standard ID-aligned visual state, a complementary
visual state can expose feature responses beyond the dominant ID
direction. Jointly evaluating these visual states against both ID and
negative semantic references provides richer evidence than enriching
the text side alone. This leads to a dual-modal perspective in which
negative information is characterized simultaneously in the visual
and semantic spaces.

Accordingly, we propose \textbf{Dual-Negative Multimodal Prompt
Learning (DNMPL)}, a MaPLe-based
framework~\cite{khattakMaPLe} that jointly models negative evidence
in the visual and semantic modalities. DNMPL first learns a positive
visual branch that preserves standard ID alignment. A negative visual
branch is then initialized from the positive branch and optimized
through gradient reversal, producing a controlled deviation from the
original ID-aligned representation. The negative branch is not
intended to represent unknown categories directly; instead, it
provides a complementary visual state that captures responses beyond
the dominant ID semantic direction. Figure~\ref{fig:motivation}
illustrates this motivation through a real near-OOD case.

To complement visual-side negative modeling, we introduce
\emph{confusion-guided negative semantics}. Rather than relying on an
external vocabulary, auxiliary OOD samples, or additional
negative-prompt training, we derive negative semantic references from
the confusion statistics of ID predictions. Frequently confused
classes characterize directions along which the few-shot ID boundary
is semantically ambiguous, enabling the construction of a compact and
data-driven negative textual reference set.

DNMPL combines positive and negative visual states with ID and
negative semantic references, yielding four complementary
visual--semantic interactions. These responses jointly characterize
ID alignment, visual deviation, semantic rejection, and their
cross-modal relationships, and are integrated into a unified OOD
score. In this way, DNMPL turns text-dominated negative modeling into
a dual-negative multimodal framework without requiring auxiliary OOD
supervision or external semantic resources.

Extensive experiments demonstrate that DNMPL establishes 
state-of-the-art performance among the compared few-shot OOD
detection methods. The improvements are particularly pronounced on
challenging near-OOD benchmarks, where small semantic gaps make
evidence from a single ID-aligned visual representation insufficient
for detection.

Our contributions are summarized as follows:
\begin{itemize}
    \item We propose a dual-negative multimodal framework for few-shot
    OOD detection that models negative evidence in both visual and
    semantic spaces through four complementary visual--semantic
    interactions.

    \item We develop a gradient-reversed negative visual branch that
    learns a controlled complementary representation, together with
    confusion-guided negative semantics derived solely from ID
    prediction statistics.

    \item DNMPL achieves state-of-the-art performance among the
    compared few-shot methods, improving FPR95/AUROC by 2.01/0.41
    points on the standard benchmark and by 4.81/3.39 points on the
    more challenging near-OOD benchmark.
\end{itemize}

\section{Related Work}

\subsection{Post-hoc OOD Detection}

Post-hoc OOD detectors operate on a pre-trained classifier without changing its original training procedure. Output-based methods derive confidence directly from logits, including MSP~\cite{hendrycks2017baseline}, ODIN~\cite{liang2018enhancing}, and energy-based scoring~\cite{liu2020energy}. Feature-based methods instead exploit representation geometry. Mahalanobis distance~\cite{lee2018simple} models class-conditional feature distributions, KNN~\cite{sun2022out} measures proximity to ID samples, and ViM~\cite{wang2022vim} and fDBD~\cite{fdbd2024} combine feature statistics with classifier geometry. Other methods, such as DICE~\cite{sun2022dice}, ASH~\cite{djurisic2023extremely}, SCALE~\cite{xu2024scaling}, NCI~\cite{11094805}, and AdaSCALE~\cite{regmi2026adascale}, modify intermediate activations to amplify OOD-sensitive signals. These approaches are effective in fully supervised settings but depend on decision boundaries or ID statistics that are difficult to estimate from few-shot data.

\subsection{Vision-Language Models and Prompt Learning}

CLIP~\cite{radford2021learning} learns transferable visual--semantic representations through image--text contrastive pre-training. Prompt learning adapts CLIP by replacing hand-crafted templates with learnable context tokens while keeping most of the backbone fixed. CoOp~\cite{zhou2022coop} learns task-specific textual prompts, while CoCoOp~\cite{cocoop} conditions prompts on individual images to improve generalization. MaPLe~\cite{khattakMaPLe} further couples textual and visual prompts, enabling coordinated adaptation of both modalities. Unlike text-only adaptation, multimodal prompting can directly reshape the visual representation through learnable visual tokens. This capability provides the basis for DNMPL, which extends negative modeling beyond textual references to the visual branch.

\subsection{CLIP-based OOD Detection}

CLIP-based OOD detection has been studied under both zero-shot and few-shot settings. Zero-shot methods exploit the pre-trained semantic space without downstream adaptation or labeled OOD training data. MCM~\cite{ming2022delving} measures the maximum similarity between an image and ID textual concepts. ZOC~\cite{esmaeilpour2022zero} expands the candidate concept space, while CLIPN~\cite{wang2023clipn}, NegLabel~\cite{jiang2024negative}, and CSP~\cite{NEURIPS2024_967017db} introduce or organize negative semantic references to improve rejection.

Few-shot methods adapt prompts using a small labeled ID set. LoCoOp~\cite{miyai2023locoop} introduces local outlier-aware regularization, and Local-Prompt~\cite{localprompt} exploits local visual information. SCT~\cite{yu2024sct} introduces self-calibrated prompt tuning, while FA~\cite{lu2025fa} learns forced prompts for OOD detection. OSPCoOp~\cite{Xu_2025_CVPR} further improves outlier-aware prompt optimization. NegPrompt~\cite{li2024learning} and LSN~\cite{nie2024out} explicitly learn negative textual prompts using proxy supervision or ID data. These approaches include local visual cues and proxy supervision; our focus is instead on learning a complementary visual state through gradient-reversed visual prompts.

Despite these advances, negative evidence is represented predominantly on the text side, whereas positive and negative semantics are evaluated using the same ID-aligned visual representation. DNMPL addresses this modality asymmetry by learning a complementary negative visual state and confusion-guided negative semantic references. The four resulting cross-modal interactions are jointly incorporated into the final OOD score.

\section{Methodology}

\begin{figure*}[t]
    \centering
    \includegraphics[width=0.9\textwidth]{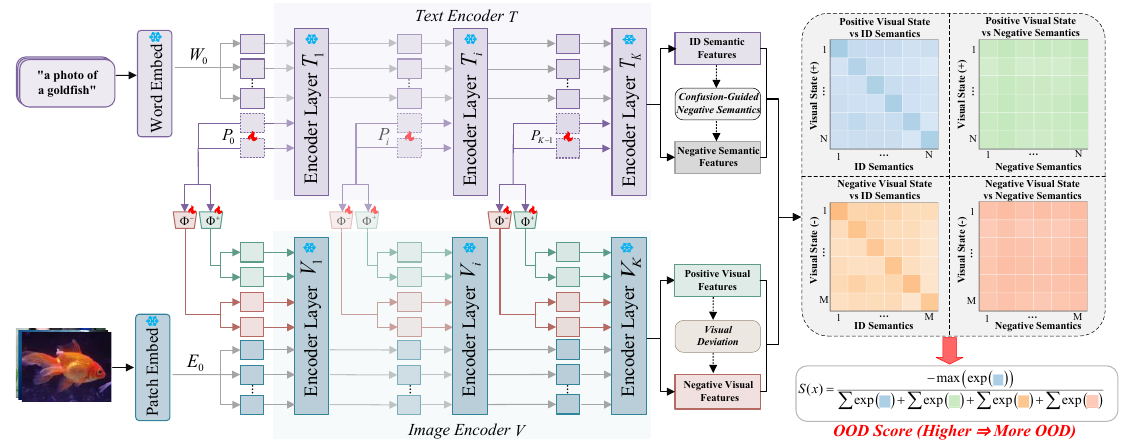}
    \caption{
    Overview of DNMPL. A positive visual branch preserves ID
    alignment, while a gradient-reversed negative branch provides
    a complementary visual state $z^{-}$ alongside $z^{+}$.
    Visual deviation is a training-time stopping signal, not the inference score. Confusion-guided
    negative semantics characterize ambiguous semantic directions,
    and the resulting four visual--semantic interactions are
    integrated into the final OOD score.
    }
    \label{fig:framework}
\end{figure*}

\subsection{Overview}

DNMPL extends MaPLe~\cite{khattakMaPLe} with dual visual prompt
branches and confusion-guided negative semantic prototypes. The
positive branch learns the standard ID-aligned representation,
whereas the negative branch is initialized from the positive branch
and trained to deviate from the dominant ID direction using
deviation-monitored early stopping. On the semantic side, negative references are
constructed from the confusion patterns of ID predictions without
auxiliary OOD data or external semantic resources during adaptation.

This design addresses the modality asymmetry of existing CLIP-based
OOD methods, where negative evidence is mainly introduced through
textual prompts while the visual representation remains centered on
ID recognition. DNMPL instead models complementary evidence in both
modalities and combines two visual states with ID and negative
semantic references for OOD scoring.

\subsection{Dual Visual Prompt Learning}

Let $f_t$ and $f_v$ denote the frozen CLIP text and image encoders,
respectively, and let $N$ be the number of ID classes.
Let $\mathbf{P}=\{P^i\}_{i=1}^{K}$ denote the textual prompts
inserted into the first $K$ layers of the text encoder. For class
$c_j$, its normalized textual prototype is
\begin{equation}
t_j=
\frac{f_t(\mathbf{P},c_j)}
{\|f_t(\mathbf{P},c_j)\|_2}.
\end{equation}
We write $\mathcal{T}^{+}=\{t_j\}_{j=1}^{N}$ for the ID semantic
prototype set.

For branch $s\in\{+,-\}$, each textual prompt is projected into the
visual space through a branch-specific mapping:
\begin{equation}
\tilde{P}^{s,i}=\Phi^{s,i}(P^i).
\end{equation}
The resulting visual prompt set
$\tilde{\mathbf{P}}^{s}=\{\tilde{P}^{s,i}\}_{i=1}^{K}$ produces
\begin{equation}
z^{s}(x)=
\frac{f_v(x;\tilde{\mathbf{P}}^{s})}
{\|f_v(x;\tilde{\mathbf{P}}^{s})\|_2},
\qquad
\ell_j^{s}(x)=
\alpha\langle z^{s}(x),t_j\rangle,
\end{equation}
where $\alpha$ is the CLIP logit scaling factor.

\noindent\textbf{Positive branch.}
The positive branch is optimized on the few-shot ID set using
\begin{equation}
\mathcal{L}_{\mathrm{pos}}
=
-\log
\frac{\exp(\ell_y^{+}(x))}
{\sum_{j=1}^{N}\exp(\ell_j^{+}(x))},
\end{equation}
where $y$ is the ID label of $x$.
It establishes the ID-discriminative representation and serves as
the reference from which the complementary visual state is derived.

\noindent\textbf{Negative branch.}
After positive training, the negative mappings $\Phi^{-}$ are
initialized from $\Phi^{+}$. All other parameters remain frozen, and
only $\Phi^{-}$ is updated. The negative branch adopts the same
classification loss,
\begin{equation}
\mathcal{L}_{\mathrm{neg}}
=
-\log
\frac{\exp(\ell_y^{-}(x))}
{\sum_{j=1}^{N}\exp(\ell_j^{-}(x))},
\end{equation}
but reverses the optimization direction:
\begin{equation}
\Phi^{-,i}
\leftarrow
\Phi^{-,i}
+
\eta_{\mathrm{neg}}
\frac{\partial\mathcal{L}_{\mathrm{neg}}}
{\partial\Phi^{-,i}}.
\end{equation}
Here, $\eta_{\mathrm{neg}}$ is the negative-branch learning rate.
The reversed update weakens the current ID alignment instead of
learning unknown-category prototypes. Since the negative branch is
initialized from the positive branch, it explores a nearby visual
state rather than producing an unrelated representation.

To prevent excessive deviation, we monitor
\begin{equation}
\mathrm{dev}
=
1-\frac{1}{B}
\sum_{i=1}^{B}
\langle z^{+}(x_i),z^{-}(x_i)\rangle
\end{equation}
where $B$ is the minibatch size. We stop negative training once
$\mathrm{dev}>\tau_{\mathrm{dev}}$, where $\tau_{\mathrm{dev}}$ is
the deviation threshold. This is a batch-level stopping criterion,
not a per-sample deviation bound. Thus, $z^{-}$ provides a
controlled complementary view of the input, exposing visual
evidence that may be unavailable when all semantic comparisons rely
only on the ID-aligned feature $z^{+}$.

\subsection{Confusion-Guided Negative Semantics}

The negative visual branch provides complementary feature-space
evidence but does not explicitly describe class-level semantic
alternatives. We therefore construct confusion-guided negative
semantics (CGNS) from the positive branch predictions on the ID
validation set.

Let $\mathbf{C}\in\mathbb{R}^{N\times N}$ denote the class-confusion
matrix. For a validation sample $(x_i,y_i)$ with predicted
probability vector $p(x_i)=\operatorname{Softmax}(\ell^{+}(x_i)/T)$
from the positive branch, we update
\begin{equation}
\mathbf{C}_{y_i}
\leftarrow
\mathbf{C}_{y_i}+p(x_i),
\end{equation}
and set the diagonal entries to zero. Soft accumulation preserves
the complete predictive distribution and captures semantic
ambiguity beyond hard misclassifications.

For each ID class, we select the three largest off-diagonal entries.
The selected classes are aggregated globally and ranked by their
selection frequency, with accumulated confusion scores used to
resolve ties. The top $M$ candidates form the negative semantic set.
Frequently selected classes correspond to directions along which
the few-shot model has difficulty maintaining a clear semantic
boundary, making them more informative than arbitrary negative
concepts.

Each selected concept is instantiated using four negative templates,
such as ``a photo that is not a \{\}'', and encoded by the frozen
text encoder:
\begin{equation}
\mathcal{T}^{-}=\{t_m^{-}\}_{m=1}^{L},\quad L=4M,
\qquad
t_m^{-}=
\frac{f_t(p_m)}
{\|f_t(p_m)\|_2},
\end{equation}
where $p_m$ denotes the instantiated prompt. CGNS converts the
model's own confusion patterns into boundary-aware semantic
evidence without additional optimization or auxiliary OOD data.

\subsection{OOD Scoring}

For a test image $x$, we aggregate the four interactions between
the positive/negative visual states and the ID/negative semantic
references. Let $T>0$ be the response temperature and define the
negative-semantic logits as
$\ell_m^{s,-}(x)=\alpha\langle z^s(x),t_m^-\rangle$:
\begin{equation}
\begin{aligned}
Z_{pp}(x)
&=\sum_{j=1}^{N}\mathrm{e}^{\ell_j^{+}(x)/T},
&
Z_{np}(x)
&=\sum_{j=1}^{N}\mathrm{e}^{\ell_j^{-}(x)/T},
\\
Z_{pn}(x)
&=\sum_{m=1}^{L}
\mathrm{e}^{\ell_m^{+,-}(x)/T},
&
Z_{nn}(x)
&=\sum_{m=1}^{L}
\mathrm{e}^{\ell_m^{-,-}(x)/T}.
\end{aligned}
\label{eq:four_interactions}
\end{equation}
The first and second subscripts denote the visual state and semantic
reference, respectively, with $p$ and $n$ indicating positive and
negative.

The final OOD score is defined as
\begin{equation}
S(x)=
-\frac{
\exp\!\left(\max_{1\leq j\leq N} \ell_j^{+}(x)/T\right)
}{
Z_{pp}(x)+Z_{np}(x)+Z_{pn}(x)+Z_{nn}(x)
}.
\label{eq:ood_score}
\end{equation} 
For OOD detection, the binary prediction is given by
\begin{equation}
\hat{y}(x)=
\begin{cases}
\mathrm{OOD}, & S(x)\geq\theta_{0.95},\\
\mathrm{ID},  & S(x)<\theta_{0.95},
\end{cases}
\label{eq:ood_decision}
\end{equation}
where $\theta_{0.95}$ denotes the $95$th percentile of the scores
computed on the ID validation set.

The numerator represents the dominant ID evidence obtained from the
positive branch, while the denominator aggregates the complete
response mass across both visual states and both semantic reference
sets. The resulting fraction can be viewed as the softmax probability
of the strongest positive-branch ID prediction over the extended
response space formed by the four visual--semantic interactions.
Accordingly, the score measures how strongly the total evidence is
concentrated on the dominant ID prediction relative to all competing
responses.

For ID samples, the strongest positive-branch ID prediction is
expected to dominate the extended response space, yielding a larger
softmax probability and thus a more negative score. For OOD samples,
the response mass is more dispersed across alternative ID classes,
the complementary visual state, and negative semantic references,
yielding a smaller probability and moving the score toward zero.
Hence, a larger score indicates stronger OOD evidence.

Importantly, DNMPL does not rely on an explicit difference between
$z^{+}$ and $z^{-}$. Instead, it evaluates their joint response
pattern against $(\mathcal{T}^{+},\mathcal{T}^{-})$, allowing the
four visual--semantic interactions to provide complementary evidence
beyond a single ID-aligned visual representation. Specifically,
$-S=q_{\mathrm{pos}}/(1+R)$, where
$q_{\mathrm{pos}}=\exp(\max_j\ell_j^+/T)/(Z_{pp}+Z_{pn})$ and
$R=(Z_{np}+Z_{nn})/(Z_{pp}+Z_{pn})$.
At equal positive evidence, larger $R$ reduces the final ID evidence.

\begin{table*}[t]
\centering
\small
\setlength{\tabcolsep}{1mm}

\begin{tabular}{lccccccccc}
\toprule
\multirow{2}{*}[-0.5ex]{Method}
& \multirow{2}{*}[-0.5ex]{\shortstack{Extra\\Info}}
& \multirow{2}{*}{Setting}
& \multirow{2}{*}[-0.5ex]{\shortstack{ID\\Acc.}}
& \multicolumn{2}{c}{Standard Avg.}
& \multicolumn{2}{c}{Near-OOD Avg.}
& \multicolumn{2}{c}{Far-OOD Avg.}
\\

\cmidrule(lr){5-6}
\cmidrule(lr){7-8}
\cmidrule(lr){9-10}

& & & 
& FPR95$\downarrow$ & AUROC$\uparrow$
& FPR95$\downarrow$ & AUROC$\uparrow$
& FPR95$\downarrow$ & AUROC$\uparrow$
\\

\midrule
\multicolumn{10}{c}{\textit{Post-hoc OOD Detection Methods}} \\

ASH
& No & Full
& \multirow{4}{*}{\textbf{76.89}}
& 27.71 & 93.94
& 71.18 & 79.82
& 24.00 & 95.00
\\

SCALE
& No & Full
&
& 27.27 & 93.86
& 65.03 & 82.29
& 21.85 & 95.28
\\

NCI
& No & Full
&
& 28.85 & 93.39
& 68.32 & 80.40
& 25.71 & 94.32
\\

AdaSCALE
& No & Full
&
& 22.67 & 95.39
& 59.01 & \textbf{86.10}
& 15.90 & 96.99
\\

\midrule
\multicolumn{10}{c}{\textit{Zero-shot CLIP-based Methods}} \\

  MCM
  & No & Zero-shot
  & \multirow{3}{*}{66.73}
  & 43.57 & 90.67
  & 84.54 & 68.91
  & 44.90 & 90.56
  \\

NegLabel
& Yes & Zero-shot
&
& 25.96 & 94.21
& 77.40 & 73.20
& 25.49 & 94.40
\\

CSP
& Yes & Zero-shot
&
& 17.63 & 95.74
& 75.89 & 74.57
& 18.83 & 95.82
\\

\midrule
\multicolumn{10}{c}{\textit{Few-shot CLIP-based Methods}} \\

  LoCoOp
  & No & 16-shot
  & 71.67
  & 28.38 & 93.32
  & 80.67 & 70.23
  & 30.68 & 92.92
  \\
  SCT
& No & 16-shot
& 71.72
& 27.62 & 93.24
& 79.73 & 70.35
& 30.84 & 92.62
\\
  Local-Prompt
  & No & 16-shot
  & 72.19
  & 28.05 & 93.55
  & 78.26 & 73.20
  & 28.15 & 93.78
  \\
  
Local-Prompt+LoCoOp
& No & 16-shot
& 73.20
& 24.90 & 94.33
& 77.11 & 73.48
& 23.67 & 94.87
\\

FA
& No & 16-shot
& 71.06
& 26.07 & 93.66
& 69.73 & 77.63
& 23.66 & 94.43
\\

OSPCoOp
& Yes & 16-shot
& 69.01
& 24.54 & 94.68
& 85.60 & 67.57
& 31.95 & 93.13
\\

\midrule

  \textbf{DNMPL}
  & No & 16-shot
  & 72.47
  & 22.53 & 95.09
  & 64.92 & 81.02
  & 19.56 & 95.85
  \\

  \textbf{DNMPL+NegLabel}
  & Yes & 16-shot
  & 72.47
  & 19.05 & 95.97
  & 58.21 & 84.33
  & 16.74 & 96.62
  \\

  \textbf{DNMPL+CSP}
  & Yes & 16-shot
  & 72.47
  & \textbf{17.23} & \textbf{96.34}
  & \textbf{57.25} & 84.76
  & \textbf{14.26} & \textbf{97.12}
  \\

\bottomrule
\end{tabular}

\caption{
Main results on the Standard and OODV1.5 benchmarks. \textit{Extra Info} indicates whether additional external
information or auxiliary tools are used. \textit{Setting} denotes the supervision setting. \textit{ID Acc.} reports the ImageNet-1K classification accuracy. All OOD results are averaged over the corresponding datasets and
reported in percentage. $\uparrow$ and $\downarrow$ indicate that higher and lower values
are better, respectively.
}
\label{tab:main_results}
\end{table*}

\section{Experiments}

\subsection{Experimental Setup}

\noindent\textbf{Datasets.}
We use ImageNet-1K as the ID dataset and evaluate DNMPL under two
few-shot OOD benchmark settings. Following the standard setting
in prior work~\cite{miyai2025tmlr-generalized}, iNaturalist
~\cite{van2018inaturalist}, SUN~\cite{xiao2010sun},
Places~\cite{zhou2017places}, and Textures
~\cite{cimpoi2014describing} are used as OOD datasets.

We further evaluate DNMPL on a more challenging benchmark that
explicitly separates near- and far-OOD shifts. SSB-Hard
~\cite{vaze2021open} and NINCO~\cite{bitterwolf2023ninco} are
used as near-OOD datasets, whereas iNaturalist, Textures, and
OpenImage-O~\cite{wang2022vim} are used as far-OOD datasets.
We refer to the combined near- and far-OOD setting as \emph{OODV1.5}.

\noindent\textbf{Comparison Methods.}
We compare DNMPL with representative post-hoc methods
ASH~\cite{djurisic2023extremely}, SCALE~\cite{xu2024scaling},
NCI~\cite{11094805}, and AdaSCALE~\cite{regmi2026adascale};
zero-shot CLIP-based methods MCM~\cite{ming2022delving},
NegLabel~\cite{jiang2024negative}, and
CSP~\cite{NEURIPS2024_967017db}; and few-shot methods
LoCoOp~\cite{miyai2023locoop}, SCT~\cite{yu2024sct},
Local-Prompt~\cite{localprompt}, FA~\cite{lu2025fa}, and
OSPCoOp~\cite{Xu_2025_CVPR}.

\noindent\textbf{Implementation Details.}
DNMPL is built upon CLIP ViT-B/16 and follows the default MaPLe
configuration~\cite{khattakMaPLe}, with prompt depth $K=10$, two
context tokens, logit scale $\alpha=100$, and response temperature $T=100$. For ImageNet-1K experiments, we set $M=128$, $\tau_{\mathrm{dev}}=0.09$, train the positive branch for 30 epochs
with a learning rate of $3.5\times10^{-3}$ and batch size 32, and
report results averaged over three random seeds. Full optimization
and training details are provided in the supplementary material.
The original CGNS bank uses the 50,000 labeled ImageNet validation
images, which also form the ID evaluation set, in addition to the
16-shot training data. A separate training-only CGNS evaluation is
reported in the appendix; it does not replace the original results.

\noindent{\textbf{Evaluation Metrics.}} 
We adopt standard metrics for OOD detection, including AUROC and FPR95~\cite{zhang2023openood}. 
AUROC measures the separability between ID and OOD samples. FPR95
is the percentage of OOD samples accepted when 95\% of ID samples
are accepted.

\begin{table}[t]
\small
\centering
\setlength{\tabcolsep}{1mm}
 
\begin{tabular}{cccc}
\toprule
Method & FPR95  & AUROC   & ID Acc.\\
\midrule
MCM  &41.21 &93.19 &87.7\\
LoCoOp       & 37.07 & 90.93  &90.2\\
SCT &15.05 & 97.08 &90.2\\
Local-Prompt   & 20.37 & 96.21  &90.8\\
FA & 12.03 & 97.52 & 90.7\\
  OSPCoOp &20.44 & 95.93 & 87.0\\
\textbf{DNMPL} & \textbf{11.57} & \textbf{97.56} &\textbf{91.1}\\
\bottomrule
\end{tabular}
\caption{Few-shot OOD detection results on ImageNet-100.}

\label{tab:ood_imagenet100}
\end{table}
\noindent\textbf{Main Results.}
Table~\ref{tab:main_results} compares DNMPL with post-hoc, zero-shot,
and few-shot OOD detection methods. Despite using only few-shot ID supervision, DNMPL remains competitive
with fully supervised post-hoc methods, although it trails
the strongest baseline on parts of OODV1.5. With the stronger negative
semantics of CSP, DNMPL+CSP further closes this gap and achieves
stronger results on most metrics.

For zero-shot comparison, DNMPL shows a clear advantage on the more challenging near-OOD benchmark, reducing FPR95 by 10.97 points and improving AUROC by 6.45 points over CSP. Further integrating the CSP semantic bank with DNMPL improves performance across all three settings, yielding gains of 0.40/0.60, 18.64/10.19, and 4.57/1.30 points in FPR95/AUROC over CSP on the standard, near-OOD, and far-OOD benchmarks. This indicates that the visual-side negative modeling of DNMPL and the semantic negative modeling of CSP provide complementary evidence.

Among the compared few-shot methods, DNMPL achieves state-of-the-art performance. Compared with the strongest few-shot baseline for each metric, it improves FPR95/AUROC by 2.01/0.41, 4.81/3.39, and 4.10/0.98 points on the standard, near-OOD, and far-OOD benchmarks. DNMPL+CSP provides further consistent gains. Detailed results are provided in the supplementary material.

\noindent\textbf{Evaluation on Subset Benchmarks.}
Table~\ref{tab:ood_imagenet100} reports the results on ImageNet-100,
where the selected 100 classes are treated as ID data and evaluated
on the standard OOD benchmarks. Compared with FA, DNMPL achieves a modest overall improvement on
ImageNet-100, together with the highest ID classification accuracy.

Table~\ref{tab:nearood_subset} further evaluates the methods on the
ImageNet-10 and ImageNet-20 near-OOD subsets. Compared with
Local-Prompt, DNMPL reduces the average FPR95 by 1.15 points and
improves AUROC by 0.14 points. These results indicate that DNMPL
remains effective across different ID label-space sizes, including
small-scale settings with limited semantic diversity.
  \begin{table}[t]
  \centering
  \small
  \setlength{\tabcolsep}{1.5pt}

  \begin{tabular}{ccccccc}
  \toprule
  \multirow{2}{*}[-0.5ex]{\textbf{Method}} &
  \multicolumn{2}{c}{\textbf{ImageNet-10}} &
  \multicolumn{2}{c}{\textbf{ImageNet-20}} &
  \multicolumn{2}{c}{\textbf{Average}} \\
  \cmidrule(lr){2-3} \cmidrule(lr){4-5} \cmidrule(lr){6-7}
   & FPR95 & AUROC
   & FPR95 & AUROC
   & FPR95 & AUROC \\
  \midrule
  MCM              & \textbf{5.00}  & 98.71 & 12.51 & 97.70 & 8.75 & 98.21 \\
  LoCoOp           & 11.20 & 97.49 & 12.00 & 97.79 & 11.60 & 97.64 \\
  SCT & 10.50 & 97.60 & 11.07 & 98.14 & 10.78 & 97.87 \\
  Local-Prompt & 5.50 & 98.80 & 9.27 & 98.42 & 7.38 & 98.61 \\
FA & 11.43 & 97.36 & \textbf{4.07} & \textbf{99.01} & 7.75 & 98.19 \\
OSPCoOp& 7.93& 97.60& 13.60& 97.61& 10.77& 97.61\\
% \rowcolor{gray!10}
DNMPL
& 5.33 & \textbf{98.84}
& 7.13 & 98.65
& \textbf{6.23} & \textbf{98.75}\\

  \bottomrule
  \end{tabular}
    \caption{
  Few-shot near-OOD detection results on ImageNet-10 and ImageNet-20.
  }
  \label{tab:nearood_subset}
  \end{table}

\section{Ablation and Visualizations}

We conduct component and hyperparameter ablations, followed by
feature and Grad-CAM visualizations to analyze the effectiveness
of DNMPL.

\noindent\textbf{Effect of Negative Visual and Semantic Modeling.}
Table~\ref{tab:ablation} evaluates the two core components of DNMPL.
Additional controls, confidence-subset results, and inference timings
are reported in the appendix.
Adding the negative visual branch reduces FPR95 by 6.47, 9.06, and
6.73 points on the standard, near-OOD, and far-OOD benchmarks,
respectively, while improving AUROC by 1.57, 4.43, and 1.56 points.
The larger gain on near-OOD data supports the need for a complementary
visual state beyond a single ID-aligned representation.

Adding CGNS further improves FPR95/AUROC by 1.41/0.40,
2.54/1.44, and 0.37/0.17 points across the three settings.
Replacing CGNS with stronger semantic banks yields additional gains;
in particular, DNMPL+CSP improves over DNMPL by 5.30/1.25,
7.67/3.74, and 5.30/1.27 points. These results show that visual-side
and text-side negative modeling provide complementary OOD evidence.

\begin{table}[t]
\centering
\small
\setlength{\tabcolsep}{1.5pt}

\begin{tabular}{@{}ccccccccc@{}}
\toprule

\multicolumn{2}{c}{Image} 
& \multicolumn{2}{c}{Text}
& \multirow{2}{*}[-0.5ex]{\shortstack{Neg. Text\\Source}}
& \multirow{2}{*}[-0.5ex]{Metric} 
& \multirow{2}{*}[-0.5ex]{\shortstack{Standard\\Avg.}} 
& \multirow{2}{*}[-0.5ex]{\shortstack{Near\\Avg.}} 
& \multirow{2}{*}[-0.5ex]{\shortstack{Far\\Avg.}} \\

\cmidrule(lr){1-2}
\cmidrule(lr){3-4}

Pos. & Neg. & ID & Neg. & & & & & \\

\midrule

  % Positive visual + ID text
  \multirow{2}{*}{\checkmark}
  & \multirow{2}{*}{-}
  & \multirow{2}{*}{\checkmark}
  & \multirow{2}{*}{-}
  & \multirow{2}{*}{-}
  & FPR95 & 30.41 & 76.52 & 26.66 \\
  &
  &
  &
  &
  &
  AUROC & 93.12 & 75.15 & 94.12 \\

  \midrule

  % Positive/negative visual + ID text
  \multirow{2}{*}{\checkmark}
  & \multirow{2}{*}{\checkmark}
  & \multirow{2}{*}{\checkmark}
  & \multirow{2}{*}{-}
  & \multirow{2}{*}{-}
  & FPR95 & 23.94 & 67.46 & 19.93 \\
  &
  &
  &
  &
  &
  AUROC & 94.69 & 79.58 & 95.68 \\

  \midrule

  % DNMPL + CGNS
  \multirow{2}{*}{\checkmark}
  & \multirow{2}{*}{\checkmark}
  & \multirow{2}{*}{\checkmark}
  & \multirow{2}{*}{\checkmark}
  & \multirow{2}{*}{CGNS}
  & FPR95 & 22.53 & 64.92 & 19.56 \\
  &
  &
  &
  &
  &
  AUROC & 95.09 & 81.02 & 95.85 \\

  \midrule

  % DNMPL + NegLabel
  \multirow{2}{*}{\checkmark}
  & \multirow{2}{*}{\checkmark}
  & \multirow{2}{*}{\checkmark}
  & \multirow{2}{*}{\checkmark}
  & \multirow{2}{*}{NegLabel}
  & FPR95 & 19.05 & 58.21 & 16.74 \\
  &
  &
  &
  &
  &
  AUROC & 95.97 & 84.33 & 96.62 \\

  \midrule

  % DNMPL + CSP
  \multirow{2}{*}{\checkmark}
  & \multirow{2}{*}{\checkmark}
  & \multirow{2}{*}{\checkmark}
  & \multirow{2}{*}{\checkmark}
  & \multirow{2}{*}{CSP}
  & FPR95
  & \textbf{17.23}
  & \textbf{57.25}
  & \textbf{14.26} \\
  &
  &
  &
  &
  &
  AUROC
  & \textbf{96.34}
  & \textbf{84.76}
  & \textbf{97.12} \\

\bottomrule

\end{tabular}

\caption{
Component ablation of DNMPL under different negative semantic constructions.
}
\label{tab:ablation}
\end{table}

  \begin{table}[t]
    \centering
    \small
    \setlength{\tabcolsep}{1mm}

    \begin{tabular}{ccccccc}
    \toprule
    \multirow{2}{*}{$M$}
    & \multicolumn{2}{c}{Standard}
    & \multicolumn{2}{c}{Near-OOD}
    & \multicolumn{2}{c}{Far-OOD} \\
    \cmidrule(lr){2-3}
    \cmidrule(lr){4-5}
    \cmidrule(lr){6-7}
    & FPR95 & AUROC & FPR95 & AUROC & FPR95 & AUROC \\
    \midrule
    32
    & 23.12 & 94.88
    & 66.31 & 80.16
    & 19.59 & 95.77 \\

    64
    & 22.75 & 94.99
    & 65.62 & 80.55
    & \textbf{19.45} & 95.83 \\

    128
    & \textbf{22.53} & \textbf{95.09}
    & 64.92 & 81.02
    & 19.56 & \textbf{95.85} \\

    256
    & 22.89 & 95.04
    & 64.22 & 81.41
    & 20.33 & 95.72 \\

    512
    & 23.42 & 95.00
    & \textbf{63.74} & \textbf{81.80}
    & 21.22 & 95.60 \\
    \bottomrule
    \end{tabular}

\caption{Sensitivity analysis of the number of negative semantic
concepts $M$ on ImageNet-1K.}
    \label{tab:effectofM}
  \end{table}

\noindent\textbf{Effect of Semantic Concept Number $M$.}
Table~\ref{tab:effectofM} studies the influence of the number of
negative semantic concepts. Increasing $M$ consistently improves
near-OOD performance, reducing FPR95 from 66.31 to 63.74 and
increasing AUROC from 80.16 to 81.80. This trend supports the role
of CGNS in covering diverse ambiguous semantic directions, which is
particularly important when ID and OOD categories are closely
related.

In contrast, excessively large $M$ slightly degrades standard and
far-OOD performance, suggesting that redundant concepts may dilute
the most informative negative evidence. The results remain relatively
stable over a broad range of $M$, and we use $M=128$ as a balanced
configuration across the three settings.
\begin{figure}[t]
    \centering

    \begin{tabular}{@{}cc@{}}
        \includegraphics[width=0.47\columnwidth]
        {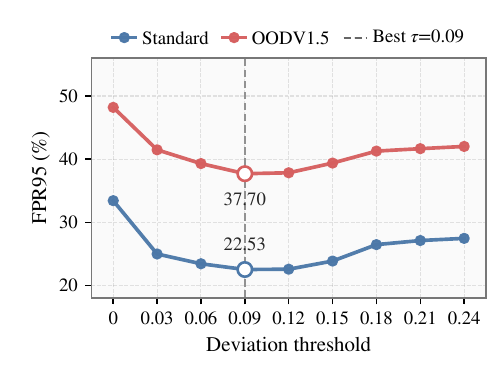}
        &
        \includegraphics[width=0.47\columnwidth]
        {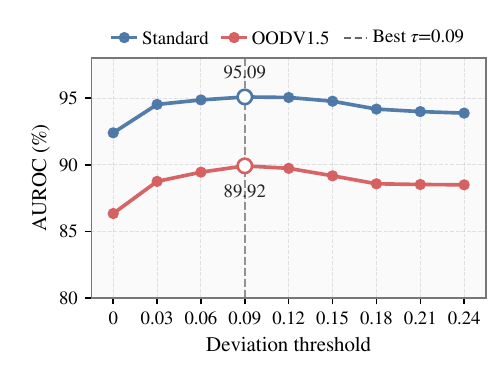}
        \\
        {\small (a) FPR95}
        &
        {\small (b) AUROC}
    \end{tabular}

    \caption{
    Effect of the deviation threshold $\tau_{\mathrm{dev}}$ on
    OOD detection performance. 
    }
    \label{fig:tau_ablation}
\end{figure}

\noindent\textbf{Effect of Deviation Threshold $\tau_{\mathrm{dev}}$.}
Fig.~\ref{fig:tau_ablation} examines the influence of
$\tau_{\mathrm{dev}}$. A small threshold keeps the negative branch
too close to the positive branch and limits the complementary visual
evidence, whereas an overly large threshold weakens the original ID
structure and degrades performance. The results remain 
stable over a moderate range, indicating that DNMPL is not overly
sensitive to this hyperparameter. We therefore use
$\tau_{\mathrm{dev}}=0.09$ as the default trade-off between
preserving ID semantics and exposing visual deviation.

\begin{figure}[t]
    \centering

    \begin{tabular}{@{}cc@{}}
        \includegraphics[width=0.47\columnwidth]
        {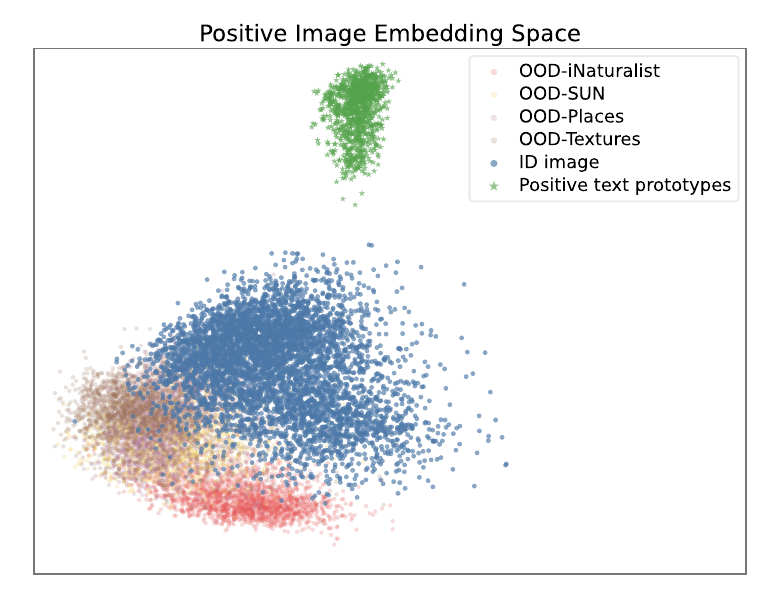}
        &
        \includegraphics[width=0.47\columnwidth]
        {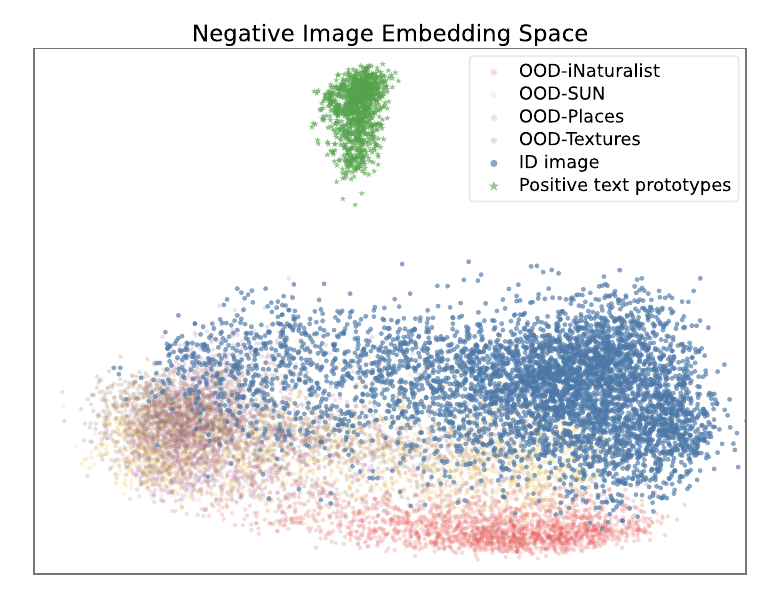}
        \\
        {\small (a) Positive Features}
        &
        {\small (b) Negative Features}
    \end{tabular}

    \caption{
    PCA projections of the positive and negative visual embedding
    spaces. }
    \label{fig:pca_embedding}
\end{figure}

\begin{figure}[t]
    \centering

    \begin{tabular}{@{}cc@{}}
        \includegraphics[width=0.47\columnwidth]
        {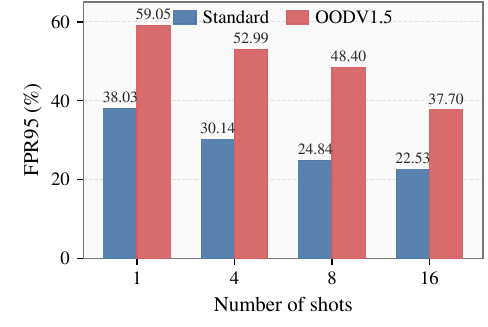}
        &
        \includegraphics[width=0.47\columnwidth]
        {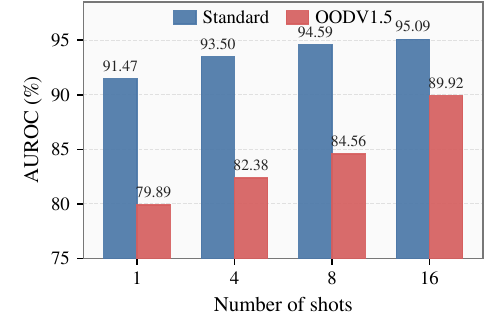}
        \\
        {\small (a) FPR95}
        &
        {\small (b) AUROC}
    \end{tabular}

    \caption{
    Effect of the number of labeled samples on the standard and
    OODV1.5 benchmarks. }
    \label{fig:shot_ablation}
\end{figure}
\noindent\textbf{Effect of Shot Number.}
Figure~\ref{fig:shot_ablation} shows that DNMPL improves consistently as more labeled ID samples become available. From 1 to 16 shots, the Standard FPR95 decreases from 38.03\% to 22.53\%, while AUROC increases from 91.47\% to 95.09\%. The improvement is more
pronounced on OODV1.5, where FPR95 drops from 59.05\% to 37.70\% and AUROC rises from 79.89\% to 89.92\%. These monotonic trends are consistent with additional ID supervision producing more stable prompt adaptation, controlled visual deviation, and confusion
statistics, particularly under challenging near-distribution shifts.

\noindent\textbf{Feature Space Visualization.}
Fig.~\ref{fig:pca_embedding} presents two-dimensional PCA
projections of the positive and negative visual embeddings. The
positive branch retains noticeable ID--OOD overlap because it is
optimized primarily for ID discrimination. In contrast, the negative
branch produces clearer separation, particularly for samples that
remain close to the ID region in the positive space. This qualitative
difference supports our motivation that a complementary visual state
can reveal OOD-sensitive structure unavailable from a single
ID-aligned representation.

\begin{figure}[t]
    \centering
    \includegraphics[width=0.95\linewidth]{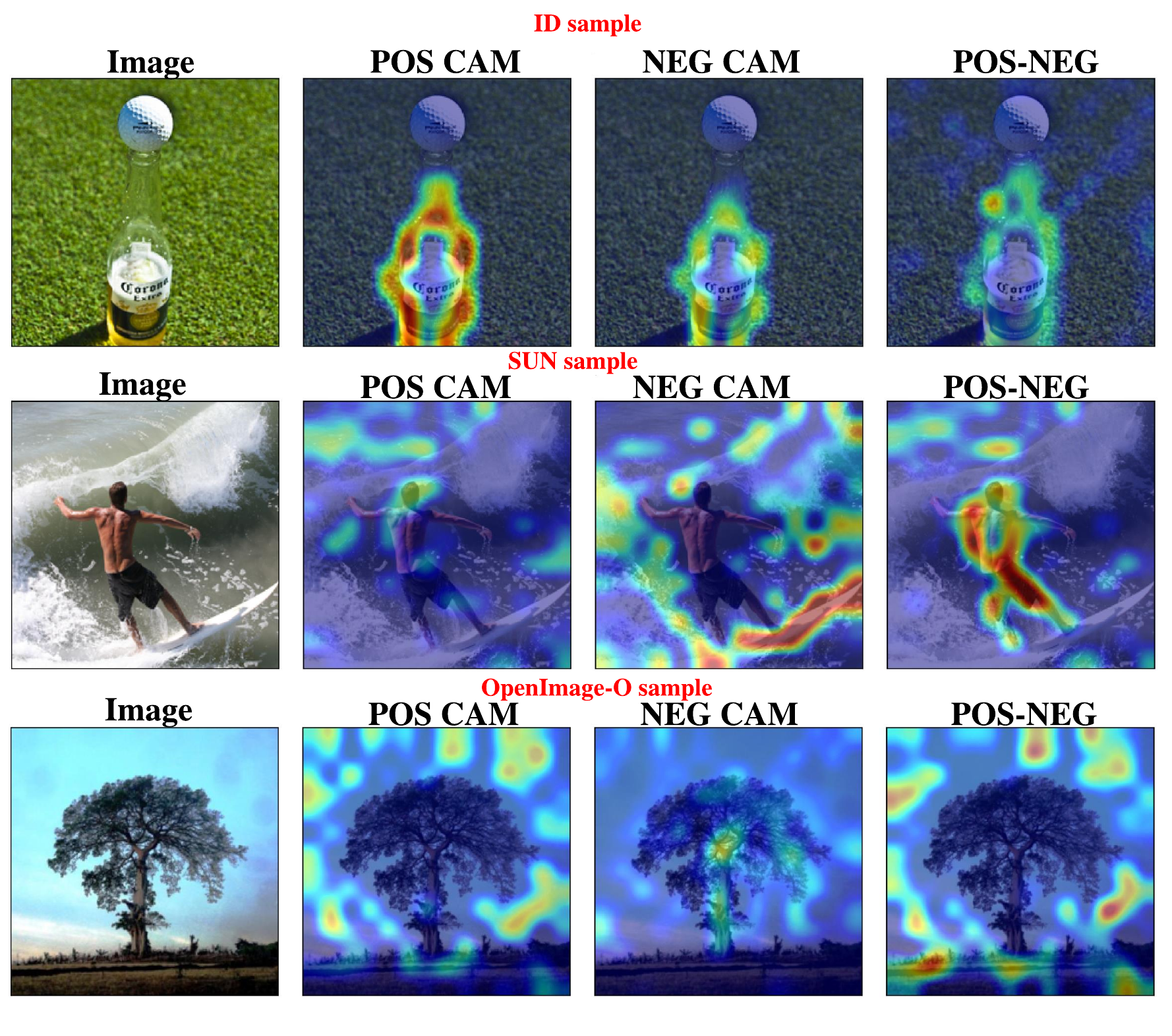}
    \caption{
    Comparison of semantic responses under the positive and negative
    visual branches for the displayed ID, SUN, and OpenImage-O examples.
    Each branch uses its own predicted ID class. POS$-$NEG shows
    the positive part of the raw activation difference, with shared
    99th-percentile scaling for display.
    }
    \label{fig:cam_vis}
\end{figure}
\noindent\textbf{Heatmap Visualizations.}
Fig.~\ref{fig:cam_vis} compares the Grad-CAM responses of the two
visual branches. In the displayed ID example, the negative branch
largely preserves the dominant object-centric regions. The OOD
examples exhibit shifts toward different object or contextual regions.
These qualitative cases illustrate complementary semantic responses;
the appendix reports full-dataset class-switching rates.

\section{Conclusion}

We presented DNMPL, a dual-negative multimodal prompt learning
framework for few-shot OOD detection. DNMPL extends negative
modeling beyond the textual space by learning a controlled
complementary visual state and combines it with confusion-guided
negative semantics through four visual--semantic interactions. This
design provides richer rejection evidence than relying on a single
ID-aligned visual representation.

Experiments show that DNMPL achieves state-of-the-art performance
among the compared few-shot methods across the standard, near-OOD,
and far-OOD benchmarks, with particularly clear gains under near-OOD
shifts. Combining DNMPL with NegLabel or CSP further improves
performance, supporting the complementarity of visual modeling
and stronger negative semantic references. The current implementation
is restricted to ViT-based CLIP. Generalization to other backbones
and multimodal architectures remains future work.

\bibliography{aaai2027}

\ifdefined\arxivversion
% Extended version only: start the appendix after the references.
\clearpage
% Prevent stretched paragraph/equation spacing.
\raggedbottom
\appendix
\setcounter{section}{0}
\setcounter{figure}{0}
\setcounter{table}{0}
\setcounter{equation}{0}
\renewcommand{\thesection}{\Alph{section}}
\renewcommand{\thesubsection}{\thesection.\arabic{subsection}}
\renewcommand{\thefigure}{S\arabic{figure}}
\renewcommand{\thetable}{S\arabic{table}}
\renewcommand{\theequation}{S\arabic{equation}}
\renewcommand{\thealgorithm}{S\arabic{algorithm}}
\section{Additional Implementation Details}

\subsection{Datasets, Splits, and Evaluation}
\label{sec:supp:evaluation_protocol}

ImageNet-1K~\cite{deng2009imagenet} is the in-distribution (ID) dataset. Each
training partition contains 16 labeled images from each of its 1,000 classes.
The Standard benchmark contains iNaturalist~\cite{van2018inaturalist},
SUN~\cite{xiao2010sun}, Places~\cite{zhou2017places}, and
Textures~\cite{cimpoi2014describing}. The near-OOD group contains
SSB-Hard~\cite{vaze2021open} and NINCO~\cite{bitterwolf2023ninco}; the far-OOD
group contains iNaturalist, Textures, and
OpenImage-O~\cite{wang2022vim}. Repeated datasets retain the same samples and
evaluation protocol in both benchmark groupings.

We use three fixed ImageNet-1K 16-shot partitions, each containing 16,000 images. They define three independent runs and are never
merged. DNMPL-family results are obtained by
first computing every ID--OOD dataset pair independently, taking the
unweighted macro-average within each benchmark group, and finally averaging
the three runs. This order avoids weighting a dataset by its sample count.

We report AUROC and FPR95 in percent following the OpenOOD
protocol~\cite{zhang2023openood}. AUROC measures threshold-independent
ranking. FPR95 is the fraction of OOD samples accepted at the operating point
that retains 95\% of ID samples. A larger DNMPL score indicates stronger OOD
evidence; the ID validation scores determine the operating threshold.

\subsection{Model and Optimization}

DNMPL uses CLIP ViT-B/16~\cite{radford2021learning} and MaPLe-style
multimodal prompts~\cite{khattakMaPLe}. The prompt depth is $K=10$, the context
length is two tokens, and the CLIP logit scale is $\alpha=100$. Images are
resized and cropped to $224\times224$ and normalized with the CLIP statistics.
Training uses random resized crops and horizontal flips; evaluation uses
bicubic resizing followed by a center crop.

The positive branch is optimized for 30 epochs by SGD with batch size 32,
momentum 0.9, weight decay $5\times10^{-4}$, and learning rate
$3.5\times10^{-3}$. A one-epoch warm-up is followed by cosine decay. The
negative branch is initialized from the positive visual mappings. The text
side and positive branch are then frozen, and only the trainable negative
visual mappings are updated through gradient reversal with coefficient 1.
The negative-stage learning rate is $5\times10^{-5}$ at the first epoch and
cosine-decays to $10^{-5}$ over 10 epochs; any subsequent update retains the
terminal rate. The selected negative state is the first state for which the
monitored deviation reaches
$\tau_{\mathrm{dev}}=0.09$.

For a minibatch of size $B$, the monitored quantity is
\begin{equation}
\overline{\delta}
=1-\frac{1}{B}\sum_{i=1}^{B}
\left\langle z^{+}(x_i),z^{-}(x_i)\right\rangle,
\label{eq:supp:batch_deviation}
\end{equation}
where both visual states are $\ell_2$-normalized. The response temperature is
$T=100$. CGNS retains $M=128$ confusion-guided concepts and encodes each with
four fixed negative templates, yielding 512 negative textual prototypes.
Training uses automatic mixed precision on one GPU, and the same evaluation
configuration is used for every dataset.

\subsection{Training and Semantic Construction}

Algorithm~\ref{alg:supp:training} summarizes the two training stages.
The deviation criterion monitors a minibatch average, not a uniform
pointwise bound. No OOD samples are used for training.
\begin{algorithm}[!tb]
\small
\caption{Dual-negative multimodal prompt training}
\label{alg:supp:training}
\begin{algorithmic}[1]
\REQUIRE ID training set $\mathcal D_{\mathrm{tr}}$; frozen CLIP encoders
$(f_v,f_t)$; deviation threshold $\tau_{\mathrm{dev}}$
\ENSURE Multimodal prompts $\Psi$, positive mappings $\Phi^{+}$, and
deviation-selected negative mappings $\Phi^{-}$
\STATE Initialize $\Psi$ and $\Phi^{+}$ using the MaPLe parameterization
\FOR{each positive-stage minibatch $\{(x_i,y_i)\}_{i=1}^{B}$}
  \STATE Encode normalized ID prototypes
  $t_j\leftarrow\operatorname{norm}(f_t(\Psi,c_j))$
  \STATE Encode $z_i^{+}\leftarrow
  \operatorname{norm}(f_v(x_i;\Phi^{+},\Psi))$
  \STATE $\ell_{ij}^{+}\leftarrow
  \alpha\langle z_i^{+},t_j\rangle$
  \STATE Update $(\Psi,\Phi^{+})$ by ID cross-entropy
\ENDFOR
\STATE Initialize $\Phi^{-}\leftarrow\Phi^{+}$; freeze
$\Psi,\Phi^{+}$ and the text side; update only the trainable part of $\Phi^{-}$
\REPEAT
  \STATE Encode normalized states $z_i^{+}$ and $z_i^{-}$
  \STATE Measure $\overline{\delta}\leftarrow
  1-B^{-1}\sum_i\langle z_i^{+},z_i^{-}\rangle$
  \IF{$\overline{\delta}<\tau_{\mathrm{dev}}$}
    \STATE Apply gradient reversal to the negative visual path
    \STATE Update only $\Phi^{-}$ by the same ID cross-entropy
  \ENDIF
\UNTIL{$\overline{\delta}\geq\tau_{\mathrm{dev}}$}
\STATE \textbf{return} $(\Psi,\Phi^{+},\Phi^{-})$
\end{algorithmic}
\end{algorithm}

For a selected concept $c$, the four templates are ``a photo that is not a
$c$,'' ``a photo of something other than a $c$,'' ``an image without any
$c$,'' and ``an unfamiliar object, not a $c$.'' This produces $L=4M=512$
normalized textual prototypes without an external vocabulary.

\section{Full Per-Dataset Results}

Tables~\ref{tab:supp:standard_full} and~\ref{tab:supp:near_far_full}
report FPR95/AUROC (\%) for each dataset. Supervision settings are
listed separately; DNMPL-family results follow
Section~\ref{sec:supp:evaluation_protocol}. The NegLabel and CSP variants
replace only the semantic bank, keeping the visual branches and score
unchanged.

\begin{table*}[!tb]
\centering
\small
\renewcommand{\arraystretch}{1.12}
\setlength{\tabcolsep}{4.3pt}
\begin{tabular}{@{}lccccc@{}}
\toprule
Method & iNaturalist & SUN & Places & Textures & Standard Avg. \\
\midrule
\multicolumn{6}{c}{\textit{Full-data post-hoc methods}} \\
ASH        & 18.97/96.38 & 31.58/92.96 & 41.69/90.45 & 18.59/95.98 & 27.71/93.94 \\
SCALE      & 16.26/96.82 & 32.28/92.58 & 42.50/90.16 & 18.04/95.90 & 27.27/93.86 \\
NCI        & 19.60/96.15 & 31.65/92.48 & 42.88/89.76 & 21.28/95.16 & 28.85/93.39 \\
AdaSCALE-A & 11.70/97.76 & 31.49/93.45 & 32.88/93.16 & 14.59/97.21 & 22.67/95.39 \\
\midrule
\multicolumn{6}{c}{\textit{Zero-shot CLIP methods}} \\
MCM      & 32.86/94.18 & 38.18/92.56 & 43.84/90.10 & 59.40/85.83 & 43.57/90.67 \\
NegLabel &  2.05/99.47 & 21.26/95.40 & 35.12/91.94 & 45.43/90.03 & 25.96/94.21 \\
CSP      &  1.51/99.60 & 13.62/96.70 & 29.32/92.95 & 26.08/93.73 & 17.63/95.74 \\
\midrule
\multicolumn{6}{c}{\textit{Few-shot CLIP methods}} \\
LoCoOp       & 15.88/96.44 & 22.60/95.15 & 31.41/92.24 & 43.62/89.42 & 28.38/93.32 \\
SCT          & 15.17/96.68 & 20.85/95.36 & 29.68/92.44 & 44.79/88.47 & 27.62/93.24 \\
Local-Prompt &  8.70/98.03 & 23.36/94.97 & 32.47/92.26 & 47.68/88.96 & 28.05/93.55 \\
FA           & 13.90/96.63 & 28.09/93.34 & 30.15/92.46 & 32.13/92.22 & 26.07/93.66 \\
OSPCoOp      & 21.02/96.01 & 17.79/96.61 & 25.13/93.88 & 34.20/92.21 & 24.54/94.68 \\
\textbf{DNMPL}          & 13.11/97.12 & 25.73/94.66 & 21.68/94.95 & 29.60/93.63 & 22.53/95.09 \\
\textbf{DNMPL+NegLabel} &  5.97/98.67 & 20.07/95.79 & 19.57/95.63 & 30.60/93.80 & 19.05/95.97 \\
\textbf{DNMPL+CSP}      &  4.22/99.04 & 19.72/95.81 & 18.80/95.79 & 26.21/94.71 & 17.23/96.34 \\
\bottomrule
\end{tabular}
\caption{Complete per-dataset results on the Standard benchmark. Each entry
is FPR95/AUROC (\%).}
\label{tab:supp:standard_full}
\end{table*}

\begin{table*}[!tb]
\centering
\small
\renewcommand{\arraystretch}{1.12}
\setlength{\tabcolsep}{1.7pt}
\begin{tabular}{@{}lcccccccc@{}}
\toprule
Method & SSB-Hard & NINCO & Near Avg. & iNaturalist & Textures & OpenImage-O & Far Avg. \\
\midrule
\multicolumn{8}{c}{\textit{Full-data post-hoc methods}} \\
ASH        & 78.83/75.54 & 63.53/84.09 & 71.18/79.82 & 18.97/96.38 & 18.59/95.98 & 34.43/92.66 & 24.00/95.00 \\
SCALE      & 71.73/78.88 & 58.33/85.69 & 65.03/82.29 & 16.26/96.82 & 18.04/95.90 & 31.24/93.12 & 21.85/95.28 \\
NCI        & 74.04/77.02 & 62.60/83.79 & 68.32/80.40 & 19.60/96.15 & 21.28/95.16 & 36.25/91.66 & 25.71/94.32 \\
AdaSCALE-A & 64.11/84.29 & 53.90/87.90 & 59.01/86.10 & 11.70/97.76 & 14.59/97.21 & 21.42/96.02 & 15.90/96.99 \\
\midrule
\multicolumn{8}{c}{\textit{Zero-shot CLIP methods}} \\
MCM      & 89.21/64.07 & 79.87/73.76 & 84.54/68.91 & 32.86/94.18 & 59.40/85.83 & 42.43/91.67 & 44.90/90.56 \\
NegLabel & 85.35/69.67 & 69.46/76.73 & 77.40/73.20 &  2.05/99.47 & 45.43/90.03 & 29.00/93.70 & 25.49/94.40 \\
CSP      & 82.93/71.82 & 68.85/77.33 & 75.89/74.57 &  1.51/99.60 & 26.08/93.73 & 28.88/94.13 & 18.83/95.82 \\
\midrule
\multicolumn{8}{c}{\textit{Few-shot CLIP methods}} \\
LoCoOp       & 86.55/67.73 & 74.79/72.73 & 80.67/70.23 & 15.88/96.44 & 43.62/89.42 & 32.55/92.90 & 30.68/92.92 \\
SCT          & 85.26/68.11 & 74.19/72.59 & 79.73/70.35 & 15.17/96.68 & 44.79/88.47 & 32.56/92.71 & 30.84/92.62 \\
Local-Prompt & 85.29/68.43 & 71.24/77.97 & 78.26/73.20 &  8.70/98.03 & 47.68/88.96 & 28.08/94.34 & 28.15/93.78 \\
FA           & 73.10/76.78 & 66.37/78.47 & 69.73/77.63 & 13.90/96.63 & 32.13/92.22 & 24.95/94.43 & 23.66/94.43 \\
OSPCoOp      & 91.60/63.29 & 79.60/71.85 & 85.60/67.57 & 21.02/96.01 & 34.20/92.21 & 40.64/91.18 & 31.95/93.13 \\
\textbf{DNMPL}          & 67.54/80.11 & 62.29/81.93 & 64.92/81.02 & 13.11/97.12 & 29.60/93.63 & 15.96/96.81 & 19.56/95.85 \\
\textbf{DNMPL+NegLabel} & 58.43/83.77 & 58.00/84.89 & 58.21/84.33 &  5.97/98.67 & 30.60/93.80 & 13.65/97.40 & 16.74/96.62 \\
\textbf{DNMPL+CSP}      & 58.40/83.82 & 56.10/85.69 & 57.25/84.76 &  4.22/99.04 & 26.21/94.71 & 12.37/97.62 & 14.26/97.12 \\
\bottomrule
\end{tabular}
\caption{Complete per-dataset results on the near- and far-OOD benchmarks.
Each entry is FPR95/AUROC (\%).}
\label{tab:supp:near_far_full}
\end{table*}

\section{Analysis of the Negative Visual State}

We isolate the contribution of the negative visual state while retaining both
semantic banks. Define
\begin{equation}
\begin{aligned}
A_{\max}(x)&=\exp\!\left(\max_j \ell_j^{+}(x)/T\right),\\
D_{+}(x)&=Z_{pp}(x)+Z_{pn}(x),\\
D_{-}(x)&=Z_{np}(x)+Z_{nn}(x).
\end{aligned}
\end{equation}
Since $S(x)=-A_{\max}(x)/(D_{+}(x)+D_{-}(x))$, let $E(x)=-S(x)>0$ denote
the corresponding ID-evidence magnitude. As an analytical one-state
reference, define
\begin{equation}
E_{+}(x)=\frac{A_{\max}(x)}{D_{+}(x)},
\qquad
r_v(x)=\frac{D_{-}(x)}{D_{+}(x)}.
\end{equation}
The complete evidence admits the exact decomposition
\begin{equation}
E(x)=\frac{E_{+}(x)}{1+r_v(x)}.
\label{eq:supp:visual_decomposition}
\end{equation}
The negative visual state therefore does not act as an independent response
drop. Instead, it modulates the positive-state evidence through its joint
responses to the same ID and negative semantic references.

For an ID sample $x_{\mathrm I}$ and an OOD sample $x_{\mathrm O}$, their
log-evidence margin decomposes as
\begin{equation}
\log\frac{E(x_{\mathrm I})}{E(x_{\mathrm O})}
=\Delta_{+}(x_{\mathrm I},x_{\mathrm O})
+\Delta_{v}(x_{\mathrm I},x_{\mathrm O}),
\label{eq:supp:pairwise_margin}
\end{equation}
where
\begin{equation}
\begin{aligned}
\Delta_{+}
&=\log\frac{E_{+}(x_{\mathrm I})}{E_{+}(x_{\mathrm O})},\\
\Delta_{v}
&=\log\frac{1+r_v(x_{\mathrm O})}{1+r_v(x_{\mathrm I})}.
\end{aligned}
\end{equation}
When the two samples have comparable positive-state evidence, the second term
determines their separation. In particular, if
$E_{+}(x_{\mathrm I})=E_{+}(x_{\mathrm O})$, then
$E(x_{\mathrm I})>E(x_{\mathrm O})$ exactly when
$r_v(x_{\mathrm O})>r_v(x_{\mathrm I})$. This identity formalizes the
motivation that the negative visual state can expose a difference hidden by a
single ID-aligned representation.

\noindent\textbf{Proposition 1 (constant-ratio rank invariance).}
If $r_v(x)=c$ for every input and some constant $c>0$, the negative visual
state cannot alter the ranking induced by $E_{+}$.

\noindent\emph{Proof.}
Equation~\eqref{eq:supp:visual_decomposition} gives
$E(x)=E_{+}(x)/(1+c)$. Every score is multiplied by the same positive
constant, so all pairwise orderings and ranking-based OOD metrics are
preserved. If $z^{-}(x)=z^{+}(x)$ for every input, then
$D_{-}(x)=D_{+}(x)$ and $c=1$. \hfill$\square$

Merely duplicating the positive state therefore cannot improve detection.
Input-dependent variation in $r_v(x)$ is necessary for a ranking change,
although it is not sufficient to guarantee that the new ranking is better.

\noindent\textbf{Proposition 2 (pointwise deviation envelope).}
Assume that the visual states and all textual prototypes are
$\ell_2$-normalized. For a particular input, define
\begin{equation}
\delta(x)=1-\langle z^{+}(x),z^{-}(x)\rangle,
\qquad
c_v(x)=\frac{\alpha}{T}\sqrt{2\delta(x)}.
\end{equation}
Then
\begin{equation}
e^{-c_v(x)}\leq r_v(x)\leq e^{c_v(x)},
\label{eq:supp:response_ratio_bound}
\end{equation}
and consequently
\begin{equation}
\frac{1}{1+e^{c_v(x)}}
\leq\frac{E(x)}{E_{+}(x)}
\leq\frac{1}{1+e^{-c_v(x)}}.
\label{eq:supp:evidence_envelope}
\end{equation}

\noindent\emph{Proof.}
For any normalized textual prototype $t_u$,
\begin{equation}
\left|\frac{\ell_u^{-}(x)-\ell_u^{+}(x)}{T}\right|
\leq\frac{\alpha}{T}\|z^{-}(x)-z^{+}(x)\|_2=c_v(x),
\end{equation}
where $\|z^{-}(x)-z^{+}(x)\|_2=\sqrt{2\delta(x)}$. Exponentiating and
summing over the common ID and negative semantic banks gives
\begin{equation}
e^{-c_v(x)}D_{+}(x)\leq D_{-}(x)\leq e^{c_v(x)}D_{+}(x).
\end{equation}
Division by $D_{+}(x)$ proves
Eq.~\eqref{eq:supp:response_ratio_bound}; substitution into
Eq.~\eqref{eq:supp:visual_decomposition} proves
Eq.~\eqref{eq:supp:evidence_envelope}. \hfill$\square$

The deviation envelope uses each sample's observed $\delta(x)$.
The minibatch stopping threshold does not impose this bound uniformly on
training or test samples. These identities explain how the negative state
affects the score, but do not guarantee improved ID--OOD ordering.

\section{Additional Empirical Analysis}
\label{sec:additional_analysis}

Unless stated otherwise, these analyses use the original three trained
models and semantic banks, without retraining or changing detection
hyperparameters. Each OOD dataset uses the same full ImageNet validation
reference. Group results average datasets equally, then average model seeds.

\subsection{Class-Assignment Stability}
We measure the percentage of samples whose predicted ID class changes
between the positive and negative visual states:
\begin{equation}
\frac{100}{|\mathcal D|}\sum_{x\in\mathcal D}
\mathbb I[\arg\max_j\ell_j^+(x)\ne\arg\max_j\ell_j^-(x)].
\end{equation}
Table~\ref{tab:extra_switch} uses the full datasets for seed 1.
OOD samples switch predicted ID class more frequently than ID samples in
this run. This supports a difference in class-assignment stability rather
than a rule that every OOD sample must change class.

\begin{table}[!tb]
\centering\small
\begin{tabular}{lr}
\toprule
Dataset & Class switches (\%)\\
\midrule
ID training & 13.56\\
ID validation & 14.54\\
SSB-Hard & 22.69\\
NINCO & 32.65\\
iNaturalist & 61.52\\
Textures & 47.15\\
OpenImage-O & 43.41\\
\bottomrule
\end{tabular}
\caption{Full-dataset class-switching rates for seed 1.}
\label{tab:extra_switch}
\end{table}

\subsection{High-Confidence Near-OOD Samples}
For each model seed and near-OOD dataset, samples are ranked by
$\max_j\operatorname{Softmax}(\ell^+/T)_j$ in descending order, independently
of the negative branch and DNMPL score. All methods use identical selected
images and the full ID reference set. Each method retains its full-ID
95\% acceptance threshold, without subset-specific tuning.

\begin{table}[!tb]
\centering\small
\setlength{\tabcolsep}{2pt}
\begin{tabular}{@{}lccc@{}}
\toprule
\shortstack{Confidence\\rank} & \shortstack{Positive visual\\+ ID text} & FA & DNMPL\\
\midrule
Top 50\% & 100.00/57.10 & 93.74/64.81 & 98.47/66.45\\
25--50\% & 100.00/72.28 & 89.32/73.67 & 96.96/79.80\\
Bottom 50\% & 53.04/93.19 & 45.73/90.45 & 31.36/95.59\\
\bottomrule
\end{tabular}
\caption{Near-OOD FPR95/AUROC (\%), averaged over SSB-Hard and NINCO
and three seeds. Each half contains 24,500 SSB-Hard and 2,939 NINCO
images per seed; the 25--50\% interval contains 12,250 and 1,469.
The latter two ranges are supplementary exploratory comparisons.}
\label{tab:extra_hard}
\end{table}

On the highest-confidence half, DNMPL improves AUROC over positive-only
by 9.35 points and over FA by 1.64 points.
FA nevertheless has lower FPR95 than DNMPL on the top-half and
25--50\% subsets. DNMPL has higher AUROC on all three ranges.
The bottom half is easier and does not replace the high-confidence test.

\subsection{Scoring and Interaction Controls}
We fix the visual states and semantic bank and change only the score.
Feature distance is $1-\langle z^+,z^-\rangle$; original-class logit
decrease is $\ell_{\hat c}^+-\ell_{\hat c}^-$ with
$\hat c=\arg\max_j\ell_j^+$ fixed across branches.
Both use the prespecified direction \emph{larger change means more OOD}.
The one-state semantic baseline uses denominator $Z_{pp}+Z_{pn}$.
The fusion control standardizes this baseline's OOD score and the absolute
original-class logit change using ID training means and standard deviations,
then adds them with equal weights. No OOD-dependent weight is selected.

\begin{table}[!tb]
\centering\small
\setlength{\tabcolsep}{2pt}
\begin{tabular}{@{}p{0.44\columnwidth}cc@{}}
\toprule
Score & Near-OOD & Far-OOD\\
\midrule
Feature cosine distance & 96.32/32.42 & 89.71/42.03\\
Original-class logit decrease & 98.21/28.34 & 95.13/33.70\\
Absolute original-class logit change & 98.20/29.61 & 95.09/36.01\\
Positive visual + ID/negative text & 72.71/77.53 & 25.03/94.64\\
Positive semantic score + absolute change & 92.43/57.66 & 66.97/81.24\\
Four interactions (DNMPL) & 64.92/81.02 & 19.56/95.85\\
\bottomrule
\end{tabular}
\caption{Fixed-branch scoring controls: three-seed mean FPR95/AUROC (\%).}
\label{tab:extra_scores}
\end{table}

Directly measuring change is insufficient under these score definitions.
Negative visual responses add information beyond the one-state semantic
baseline when used in the full score.
Equation~\eqref{eq:supp:visual_decomposition} explains their role through
relative semantic response mass, not a standalone distance or drop threshold.
The comparison supports this combination, without establishing superiority
over every possible alternative scoring rule.

\begin{table}[!tb]
\centering\small
\begin{tabular}{lrr}
\toprule
Removed response & Near FPR95 & Near AUROC\\
\midrule
$Z_{np}$ & 68.82 & 79.62\\
$Z_{pn}$ & 65.05 & 80.80\\
$Z_{nn}$ & 66.40 & 80.23\\
None & 64.92 & 81.02\\
\bottomrule
\end{tabular}
\caption{Individual denominator-term ablations with the original bank.
The numerator and remaining terms are unchanged.}
\label{tab:extra_terms}
\end{table}

The three negative-involving terms contribute differently; the complete
score performs best on near-OOD among these controls.

\subsection{Random Visual Perturbation}
We replace the negative visual feature with a normalized random perturbation
of the positive feature. Its angle is calibrated to the mean
positive-to-negative cosine deviation on the corresponding ID training set.
The bank and four-way score are unchanged.
Averaging three perturbation seeds for each of the three model seeds gives
72.96/77.12 near-OOD FPR95/AUROC, versus 64.92/81.02 for DNMPL.
This supports directed reversal over this matched random-feature control.

\subsection{CGNS Data Budget}
The original bank uses the labeled ImageNet validation set, which also
supplies the ID evaluation samples. We separately reconstruct CGNS using
only the actual 16-shot training images for each checkpoint
(16,000 images per seed), keeping the trained visual branches,
128 concepts, four templates, and scoring hyperparameters fixed.
Table~\ref{tab:extra_budget} reports this separate protocol check.
It does not relabel the original main-table results as training-only.

\begin{table}[!tb]
\centering\small
\begin{tabular}{lcc}
\toprule
Benchmark & Original bank & Training-only bank\\
\midrule
Standard & 22.53/95.09 & 22.13/95.16\\
Near & 64.92/81.02 & 63.95/81.67\\
Far & 19.56/95.85 & 18.94/95.98\\
\bottomrule
\end{tabular}
\caption{CGNS data-source control: three-seed mean FPR95/AUROC (\%).}
\label{tab:extra_budget}
\end{table}

\subsection{Measured Inference Time}
We compare latency on RTX 4090D with FP32 and batch size 64,
averaging three seeds. Text features are cached and image loading is
excluded. DNMPL shares backbone weights across its two visual passes
and does not perform test-time optimization.

\begin{table}[!tb]
\centering\small
\begin{tabular}{lr}
\toprule
Method & ms/batch\\
\midrule
Positive-only & 84.39\\
DNMPL & 169.10\\
FA & 174.05\\
OSPCoOp & 176.41\\
\bottomrule
\end{tabular}
\caption{Inference time under the same hardware, precision and batch size.}
\label{tab:extra_time}
\end{table}

DNMPL roughly doubles single-state latency and is comparable to FA
and OSPCoOp in this setting.

\fi

% The reproducibility checklist is retained separately, not appended to CRC.

\end{document}